\documentclass[11pt]{article}

\usepackage[preprint]{acl}
\usepackage{times}
\usepackage{latexsym}
\usepackage[T1]{fontenc}
\usepackage[utf8]{inputenc}
\usepackage{microtype}
\usepackage{inconsolata}
\usepackage{graphicx}
\usepackage{fvextra}

\usepackage{amsmath,amssymb}
\usepackage{booktabs,tabularx}
\usepackage{multirow}
\usepackage{float}
\usepackage{stfloats}
\usepackage{xcolor}
\usepackage{xspace}
\usepackage{tikz}
\usetikzlibrary{arrows.meta,positioning,fit,backgrounds}
\newif\ifdraftnotes
\draftnotestrue

\newcommand{\method}{CareHarness\xspace}
\newcommand{\earrl}{EAR-RL\xspace}
\newcommand{\policy}{\textsc{Policy}\xspace}

\newif\ifincludeappendix

\title{CareHarness: A Biopsychosocial Clinical Reasoning Harness\\
for Longitudinal Healthcare Agents}

\author{
\textbf{Rui Sheng}\textsuperscript{1,\textdagger} \quad
\textbf{Yangliduo Lai}\textsuperscript{2,\textdagger} \quad
\textbf{Yanjie Zhang}\textsuperscript{1} \quad
\textbf{Wenshuo Zhang}\textsuperscript{1} \\
\textbf{Zixin Chen}\textsuperscript{1} \quad
\textbf{Yanna Lin}\textsuperscript{1} \quad
\textbf{Chuhan Shi}\textsuperscript{2} \quad
\textbf{Yushi Sun}\textsuperscript{1,*} \\[0.4em]
\normalfont\small
\textsuperscript{1}The Hong Kong University of Science and Technology \quad
\textsuperscript{2}Southeast University \\[0.2em]
\footnotesize
\textsuperscript{\textdagger}Equal contribution. \quad
\textsuperscript{*}Corresponding author: \texttt{ysunbp@connect.ust.hk}
}

\begin{document}
\maketitle
\begin{abstract}
Personal healthcare agents aim to support the same individual across repeated
interactions, making the ability to analyze longitudinal health records central
to reliable assistance. Although agent harnesses have improved how models use
external information and tools in multiple settings, longitudinal healthcare still
lacks a dedicated harness for organizing evolving patient data and guiding how
an agent uses them over time. We introduce \method with three components: a
BPSM-guided patient-data representation, clinician-inspired actions, and a
handbook governing their use.
We also design an \emph{Evidence-Attributed Reward for Reinforcement Learning}
(\earrl) to teach the model how to use this harness. Each evidence-gathering
action exposes source-preserving patient-record items, which we call evidence
pieces. EAR-RL scores their utility, attributes credit to the actions that
acquired them, and constructs an action-level reward.
Across all three backbones on MedMemoryBench, the strongest EAR-RL-based CareHarness variant ranks first, outperforming the strongest backbone-matched external baseline by $4.6$--$6.6$ Macro points. Standalone EAR-RL performs best with gemma3-12b-it, while sequential SFT+EAR-RL performs best with Qwen3-8B and Llama-3.1-8B-Instruct.
\end{abstract}

\section{Introduction}
\label{sec:introduction}

Personal healthcare agents are intended to support an individual across
repeated interactions.
This makes healthcare assistance inherently longitudinal: symptoms emerge or
resolve, measurements are repeated, treatments change, and later encounters
revise earlier accounts. Answering a new request therefore requires more than
locating a fact. The agent must analyze evidence distributed across time,
reconstruct the relevant course, and determine which earlier observations still
apply. Long-term conversational benchmarks already show the difficulty of
preserving information across sessions \citep{locomo}; healthcare adds the need
to reason over the evolving meaning and applicability of that information
\citep{medmemorybench}.

Agent harnesses are increasingly recognized as an important determinant of
model capability. Across embodied decision making,
web interaction, and software engineering, task-specific harness mechanisms
have improved agent performance by structuring the reasoning--action loop and
providing model-oriented action interfaces, execution feedback, and guardrails
\citep{react,sweagent}. This view also begins to shape medical agents.
For instance, ReflecTool organizes clinical tool selection, experience
retrieval, and verification, outperforming a pure language model \citep{reflectool}.
However, they primarily study episodic tool use and context management. They do not establish how a harness
should represent and act on evolving, source-dependent evidence across an
individual's longitudinal health history.

Building such a system presents two central challenges. \textbf{First, how
should we design a harness for longitudinal healthcare?} The harness must
organize heterogeneous, uncertain, conflicting, and superseded observations,
while preserving their sources and temporal relationships. It must also expose
actions for finding relevant encounters, reconstructing what happened,
following changes over time, consolidating evidence, and deciding when the
evidence is sufficient for an answer. \textbf{Second, how can a model learn to
choose and use these actions effectively?} Defining the harness action set does not
teach the model when each action should be called or whether a call has
collected evidence that is useful for the final answer. Supervision based only
on answer correctness assigns one outcome to the entire action sequence, so it
cannot distinguish useful calls from unnecessary ones. We therefore need an
intermediate reward signal that connects the collected evidence pieces to
the actions that acquired them and guides the model's action choices.

To address the first challenge, we propose \method with three components: a
patient-data representation, clinical actions, and a handbook. Because clinical
decisions depend on biological, psychological, social, and care-process factors,
the representation uses BPSM \citep{engel1977} to organize fragmented
longitudinal observations into six interpretable state families. The clinical
actions operationalize common chart-review practices---locating relevant
records, reconstructing encounters, tracing changes, consolidating evidence,
and synthesizing answers---and may be called as needed. The handbook governs
action use, the interpretation of missing or conflicting information, and the
evidence threshold for synthesis or handoff.

To address the second challenge and strengthen the model's ability to operate
the harness, we design an \emph{Evidence-Attributed Reward for Reinforcement
Learning} (\earrl). During
a CareHarness trajectory, evidence-gathering actions retrieve source-preserving
patient-record items; we refer to each retrieved item as an \emph{evidence
piece}. These pieces are progressively collected into the
evidence state used to produce the final answer. EAR-RL scores each piece
according to its usefulness for the question and then attributes the utility of
the retained pieces to the actions that acquired them, producing action-level
credit. We combine this credit with a normalized final-answer score and a step cost to
construct a dense reward. The model can
therefore receive action-level feedback instead of only one signal after the
final response.

Across all three backbones on MedMemoryBench, the strongest EAR-RL-based
CareHarness variant ranks first, outperforming the strongest backbone-matched
external baseline by $4.6$--$6.6$ Macro points. Standalone EAR-RL performs
best with gemma3-12b-it, while sequential SFT+EAR-RL performs best with
Qwen3-8B and Llama-3.1-8B-Instruct.
In summary, our contributions are:
\begin{itemize}
    \item \textbf{A three-layer harness for longitudinal healthcare data.} We
    introduce CareHarness with (i) a BPSM-guided representation that organizes
    patient information across biological, psychological, and social perspectives; (ii) a set of
    clinician-inspired actions for adaptively inspecting and using that data;
    and (iii) a handbook that governs action use, evidence sufficiency, and
    handoff.

    \item \textbf{An evidence-attributed reward for harness actions.}
    We introduce \earrl, which scores acquired evidence, assigns its marginal
    utility through dependency-valid counterfactual replay, and combines the
    resulting action credit with terminal outcome and step cost
    to construct dense action rewards.

    \item \textbf{Evaluation and diagnostic controls.} We compare CareHarness
    with fifteen reported baselines across six MedMemoryBench tasks, report gains over the
    strongest external baseline and native CareHarness, and report controlled
    harness comparisons, noisy-history results, and MedLoCoMo overall scores.
\end{itemize}

\section{Related Work}
\label{sec:related}

\paragraph{Agent harnesses for longitudinal healthcare.}
Existing medical-agent harnesses support medical tool use, structured EHR
reasoning, and simulated clinical care, but generally do not target longitudinal
data \citep{mmedagent,ehragent,agentehr,reflectool,asclepius}. Recent work has
begun to extend harnesses to longitudinal medical data: CASE gathers evidence
from longitudinal imaging and clinical records, while TRACER organizes
continuous hospital video together with clinical records \citep{case,tracer}.
Although these systems are closest to our setting, their longitudinal evidence
is centered on imaging or video. Repeated LLM--user conversations instead
create longitudinal personal health data that existing harnesses rarely
address.

\paragraph{Credit assignment for agent training.}
Training a Policy to operate a harness requires credit across a multi-step
trajectory. Prior work derives intermediate rewards from decomposed returns,
terminal outcomes, answer confidence, or retrieval-state changes
\citep{rudder,spa,igpo,pace}. Other methods attribute rewards directly from
acquired evidence or verified state transitions \citep{ica,stamp,maven,vict}.
The former can provide signals across contexts without identifying which
evidence enabled progress, whereas the latter provides grounded but
trajectory-specific credit. In our setting, clinical actions are
interdependent, so the reward must preserve action prerequisites while linking
final evidence utility to each recorded decision. We therefore use
dependency-preserving counterfactual replay to construct action-level rewards
from the collected trajectories.

\paragraph{Human--AI interfaces and tool robustness.}
Complementary work on healthcare interfaces has distilled design
knowledge for presenting model inputs, outputs, and explanations \citep{healthcaredesignpatterns,cellscout, shi2026cellprism}. These studies motivate exposing
structured evidence rather than presenting only a final answer. Furthermore, RITE shows that plausible but incorrect tool outputs can silently
propagate through multi-step workflows, underscoring the importance of source
preservation and explicit evidence checking
\citep{rite}.
These motivate us to design model-learning methods based on clinical evidence.
\section{The Design of CareHarness}
\label{sec:method}

CareHarness answers three design questions for longitudinal healthcare agents:
(1) how should complex patient data be represented and stored; (2) how should
an agent use those data to collect clinical evidence; and (3) how should that
evidence use be governed? The corresponding layers are a patient-state schema
$\mathcal{S}$, a clinical action set $\mathcal{A}$, and a handbook
$\mathcal{K}$. We denote the complete harness by
$\mathcal{C}=(\mathcal{S},\mathcal{A},\mathcal{K})$.
Specifically, given a patient history $H$, the state $S=\mathcal{S}(H)$ is built
independently of the downstream question. For request $q$, the Policy
$\pi_\theta$ selects an admissible action from $\mathcal{A}_{\mathcal{K}}$ using
the current evidence $E_t$ and operational context $c_t$:
\begin{align}
a_t &\sim \pi_\theta(\cdot\mid q,E_t,c_t),
      \quad a_t\in\mathcal{A}_{\mathcal{K}},\\
(o_t,E_{t+1})&=\mathcal{T}(S,E_t,a_t),
\label{eq:harness-transition}
\end{align}
where the deterministic executor $\mathcal{T}$ returns a source-preserving
result or a structured rejection $o_t$. The patient state remains fixed while
the working evidence evolves.

\subsection{BPSM-Guided Longitudinal Patient State}

\begin{figure*}[t]
\centering
\includegraphics[width=\linewidth]{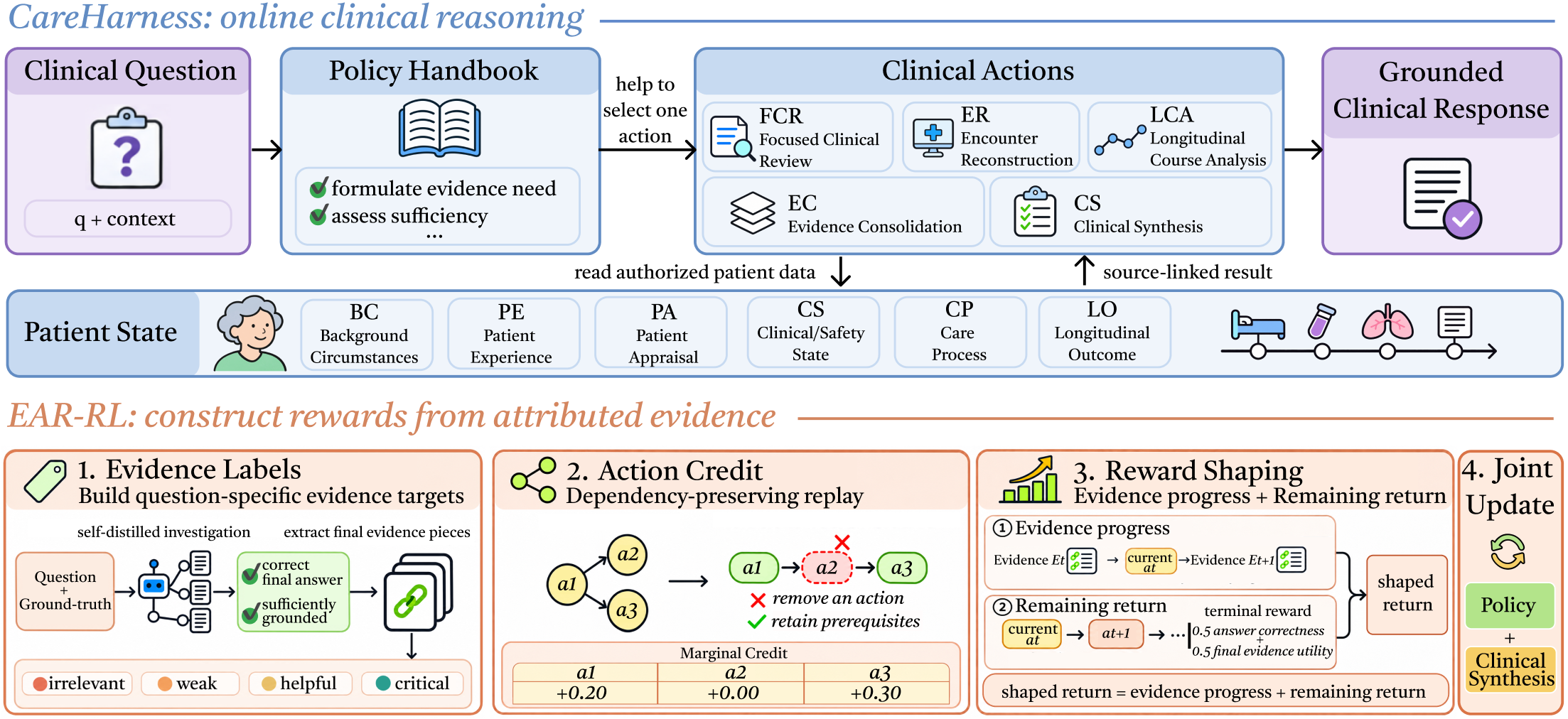} 
\caption{CareHarness separates online clinical reasoning (top) from offline EAR-RL training (bottom). Online, the Policy uses the handbook and clinical actions to assemble evidence from a BPSM-guided patient state. Offline, EAR-RL attributes evidence utility to actions and constructs rewards for joint Policy and Clinical Synthesis updates.}
\label{fig:architecture}
\end{figure*}

Healthcare decisions may depend jointly on biological findings, psychological
experience, and social conditions. We therefore use the biopsychosocial model
(BPSM) \citep{engel1977} to determine which aspects of the longitudinal record
the state should preserve. CareHarness organizes them into six
clinical-function families:
\textit{Background Circumstances (BC)}, \textit{Patient Experience (PE)}, \textit{Patient Appraisal (PA)},
\textit{Clinical/Safety State (CS)}, \textit{Care Process (CP)}, and \textit{Longitudinal Outcome (LO)}.
The state is a source-grounded graph containing semantically extracted
observations and deterministic exact-source fallback units for source coverage.
Nodes retain
provenance, time, assertion status, and clinical-function labels, while edges
preserve verified longitudinal relations without overwriting earlier claims.
The mapping from BPSM dimensions to the six state families is provided in
\ifincludeappendix\else the appendix\fi.
Then, Figure~\ref{fig:architecture} summarizes the patient state together with the
action, handbook, and learning layers in our approach.

\subsection{Clinical Actions}
\label{sec:operations}

When reviewing a longitudinal chart, a physician typically begins with the
current clinical question rather than reading every record uniformly. The
physician first locates potentially relevant records; if a finding is
ambiguous, returns to the encounter in which it was documented; and then
compares encounters to understand how the condition and care have evolved. As
evidence accumulates, the physician retains a concise, problem-oriented set of
findings and, once it is sufficient, integrates them into a clinical response.
CareHarness operationalizes this recurring practice as five clinical actions:
\begin{align}
\mathcal{A}=\mathcal{A}_{\mathrm{Policy}}
=\{\mathrm{FCR},\mathrm{ER},\mathrm{LCA},\mathrm{EC},\mathrm{CS}\}.
\end{align}
{\setlength{\parskip}{0pt}

\noindent $\Diamond$ \textit{\textbf{Focused Clinical Review (FCR).}}
First, it models the physician's targeted chart review by locating records that
may resolve the current question.

\noindent $\Diamond$ \textit{\textbf{Encounter Reconstruction (ER).}}
When a finding needs context, it mirrors returning to the original encounter.
It expands visible node or Session identifiers into existing source-linked
graph nodes from the selected Sessions. Each returned node retains its stable
identifier and exposes its bound source span for provenance inspection; the
span is attached to the node rather than introduced as a separate evidence
item.

\noindent $\Diamond$ \textit{\textbf{Longitudinal Course Analysis (LCA).}}
It compares visits across encounters to assess change, recurrence, temporal
order, and care relationships. It follows only stored, verified graph edges;
paths guide navigation but do not establish causality.

\noindent $\Diamond$ \textit{\textbf{Evidence Consolidation (EC).}}
As support accumulates, it forms a concise working evidence set while retaining
complementary findings.

\noindent $\Diamond$ \textit{\textbf{Clinical Synthesis (CS).}}
Finally, it represents the physician's integration of validated evidence into
the requested response.

All five actions are exposed through fixed, schema-validated interfaces. At
each turn, the Policy emits one structured decision that states the current
evidence status, selects one admissible action, supplies that action's typed
arguments when required (e.g., search terms, visible node or Session
identifiers, relation types, or retained evidence identifiers), and gives a
short evidence-grounded rationale. The executor checks the decision against
the live schema and authorization boundary, then returns source-preserving
results or a structured rejection.\par}

\subsection{Handbook for Governing Evidence Use}

The handbook $\mathcal{K}$ guides how the Policy uses the patient state and
clinical actions. The first part clarifies exactly what must be resolved,
including the patient, target fact or relation, setting, time, and authorized
sources. The second part states how retrieved records should be interpreted: it
distinguishes observations from recommendations and planned from completed
care, preserves negation and temporal applicability, and treats failed
retrieval as missing evidence rather than a negative finding. The third part
helps to map the remaining evidence gap to an admissible action and requires
reassessment after every result instead of a fixed action sequence. The final
part determines whether the evidence is unknown, insufficient, or sufficient,
and therefore whether the Policy should continue investigation or invoke
Clinical Synthesis.

\section{\texorpdfstring{Evidence-Attributed Reward for Reinforcement Learning}{Evidence-Attributed Reward for Reinforcement Learning}}
\label{sec:training}

Once CareHarness is defined, the model uses it through a multi-step clinical
investigation. Given a request, the Policy examines the current evidence,
invokes an action to address the remaining gap, incorporates the returned
source records, and repeats this process until the evidence is sufficient for
Clinical Synthesis. The model must therefore learn not only how to produce the
final response, but also which action to choose at each intermediate state.

Training this behavior with only final-answer supervision is difficult because
the learning signal arrives after the entire action sequence. A trajectory may
contain several dependent actions, yet its final score does not indicate which
action acquired useful evidence, which action was unnecessary, or which early
action enabled a later one. To provide a reward at the level where decisions
are made, we propose an \emph{Evidence-Attributed Reward for Reinforcement
Learning} (\earrl). EAR-RL scores the evidence retained by a
trajectory, attributes its utility to the recorded actions, and combines
these credits with the terminal outcome and step cost to construct
dense call-level rewards.

\subsection{Evidence Utility Construction}
Our goal is to quantify evidence quality at different stages of a trajectory,
providing a common utility measure for subsequent action-level credit
attribution. We first construct a question-specific candidate evidence set
from successful self-distillation trajectories. Specifically, given a
question $q$, we provide the model with its ground-truth answer and ask it to
generate an investigation trajectory, including intermediate reasoning and
evidence collection. Let $s_q\in[0,1]$ denote the task-specific final-answer
score. For binary-scored tasks, a trajectory is successful when it satisfies
the official correctness criterion. For MCD, success means exceeding a
training-split reference score obtained from the corresponding native harness;
no universal fixed threshold is imposed. We write $m_q=1$ when this
task-specific criterion is met and $m_q=0$ otherwise, and retain only
successful trajectories.
Evidence-piece annotation is performed only
after this success filter, and the original evidence pieces in the retained
final packet form the candidate set $N_q$. Thus an incorrect trajectory does
not define proxy evidence merely because it retrieved topically related
content. Since many benchmarks lack ground-truth evidence annotations, the
retained pieces serve as proxy evidence for evaluating evidence quality.

Given \(N_q\), we assess each candidate piece according to its relevance to the question and ground-truth answer. Each piece receives one of four labels: 0 (irrelevant), 1 (weakly relevant), 2 (helpful), or 3 (critical), which are mapped to utility weights \(w_n \in \{0,0,0.5,1\}\), respectively.
Here, an evidence piece is one source-linked graph node, including an
exact-source fallback unit when semantic extraction is unavailable. A node's
bound source span records its provenance but is not counted as an additional
piece.
To avoid double-counting semantically identical evidence from different memory entries, we group pieces with identical content and projected attributes, regardless of their memory identifiers. Each group \(g\) represents a unique evidence item, with target weight defined as the maximum weight among its members:
$W_g = \max_{n \in g} w_n$.
For an evidence packet \(E\), let \(M_g(E)\) denote the maximum weight among the members of group \(g\) retained in \(E\), or zero if none is retained. We define evidence coverage as
\begin{equation}
C_q(E)=
\frac{\sum_{g\in G_q}M_g(E)}
{\sum_{g\in G_q}W_g}. 
\end{equation}
This measures the proportion of candidate evidence utility retained in \(E\), while accounting for duplicate evidence only once.

Finally, we also penalize unnecessarily large evidence packets as follows:
\begin{equation}
p(E)=\lambda_{\text{size}}
\min\left(\kappa,\frac{N(E)}{B}\right),
\end{equation}
where \(N(E)\) is the number of original evidence pieces retained in \(E\), \(B\) is the packet budget, \(\lambda_{\text{size}}\) controls the penalty strength, and \(\kappa\) caps the penalty. The resulting evidence utility is
\begin{equation}
\label{eq:utility}
U_q(E)=\max(0,C_q(E)-p(E)).
\end{equation}
This utility provides a consistent measure of evidence quality across trajectory states and serves as the basis for action-level credit attribution.
Through this process, we obtain a question-specific candidate evidence set
and its associated utility annotations for each eligible question.
These questions also constitute the training data for subsequent
evidence-attributed policy optimization.

\subsection{Action Credit Calculation}

To preserve operational dependencies, we write $a_j\prec a_t$ when action $t$
uses an identifier, cursor, or other prerequisite first exposed by $a_j$. For
an action subset $S$, replay keeps the original chronological order and applies
an edit only if its prerequisites are present. Let $v(S)$ be the resulting
evidence utility, which is calculated by applying the utility function defined in Equation~\ref{eq:utility} to the evidence packet obtained after replaying action subset \(S\). The marginal credit of action $i$ is \citep{shapley}
\begin{equation}
\widehat{\phi}_i=\frac{1}{K}\sum_{k=1}^{K}
\left[v(P_i^{(k)}\cup\{i\})-v(P_i^{(k)})\right],
\label{eq:credit}
\end{equation}
where $P_i^{(k)}$ is the sampled predecessor coalition and $K$ is the number
of sampled permutations.

\subsection{Evidence-Attributed Reward Shaping}
Counterfactual replay provides a marginal credit for every recorded action.
Because training is performed on complete offline trajectories, both the
evidence progress and the remaining shaped return are deterministically
computed from the recorded trajectory.
The resulting signal depends only on the normalized final-answer score, evidence utility,
action credit, and Policy step cost.

\noindent\textbf{Calculating evidence progress.}
Counterfactual replay assigns each action $a_{q,i}$ a marginal credit
$\widehat{\phi}_{q,i}$. For the decision state immediately before action
$a_{q,t}$, we can calculate the cumulative hindsight credit as
\begin{equation}
H_{q,t}
=
U_q(E_{q,0})
+
\sum_{i<t}\widehat{\phi}_{q,i}.
\end{equation}
All terms in $H_{q,t}$ are fixed once replay is complete. We therefore compute
the progress potential as
\begin{equation}
\Phi_{q,t}=0.5H_{q,t}.
\end{equation}

\noindent\textbf{Calculating the remaining return.}
Let the terminal reward be
\begin{equation}
R_q=0.5y_q+0.5U_q(E_{q,T}),
\end{equation}
where $y_q=s_q\in[0,1]$ is the normalized final-answer score used by the
training contract and
$U_q(E_{q,T})$ measures the quality of the final evidence packet. For a
trajectory with Policy actions indexed $t,\ldots,T-1$, the base return from
state $t$ is
\begin{equation}
G_{q,t}=R_q-\sum_{j=t}^{T-1}0.01.
\end{equation}
The corresponding remaining shaped return is
\begin{equation}
V_{q,t}=G_{q,t}-\Phi_{q,t}.
\end{equation}

\noindent\textbf{Constructing the Policy signal.}
We next convert the computed potential and return into a training
signal for each recorded Policy action. A nonterminal Policy action receives
the base reward $r_{q,t}=-0.01$. After Clinical Synthesis, we append a terminal
outcome event with $r_{q,T}=R_q$ solely to compute the return to the preceding
Policy actions. This event is not itself a Policy action and does not assign a
Policy advantage to the Clinical Synthesis tokens. We augment this reward
sequence with the change in evidence progress,
giving the shaped reward
$\widetilde r_{q,t}=r_{q,t}+\Phi_{q,t+1}-\Phi_{q,t}$
\citep{shaping}. Thus, an action is rewarded when it improves the evidence
state and penalized when it adds an unnecessary step. With
$\Phi_{q,T+1}=0$, the recorded shaped return to go is
\begin{equation}
A_{q,t}^{\policy}
=
\sum_{j=t}^{T}\widetilde r_{q,j}
=G_{q,t}-\Phi_{q,t}
=V_{q,t}.
\label{eq:advantage}
\end{equation}
The permutation marginals satisfy
$\sum_{i=0}^{T-1}\widehat{\phi}_{q,i}
=U_q(E_{q,T})-U_q(E_{q,0})$. Because $R_q$ already contains the final evidence
utility, Equation~\ref{eq:advantage} can therefore be written as
\begin{equation}
A_{q,t}^{\policy}
=0.5y_q+0.5\sum_{i=t}^{T-1}\widehat{\phi}_{q,i}
-\sum_{j=t}^{T-1}0.01.
\end{equation}
Thus subtracting $\Phi_{q,t}$ removes only the evidence progress accumulated
before action $t$; the signal assigned to action $t$ retains its own marginal
credit together with the remaining downstream evidence gain and terminal
outcome.
With a zero value baseline, we set
$s_{q,t}^{\policy}=A_{q,t}^{\policy}$ as the Policy training signal.
A positive advantage increases the probability of the recorded action, whereas
a negative advantage decreases it. Because the terminal reward includes both
the normalized final-answer score and final evidence quality, this advantage
propagates the final outcome back to the preceding Policy decisions.

\subsection{Joint Training of Action Policy and Answer Generation}

We jointly train the two roles with separate weighting rules. Recorded Policy
actions are weighted by their calculated advantages
$s_{q,t}^{\policy}$. Clinical Synthesis is not advantage-weighted: after the
success filter, its answer tokens receive supervised likelihood training
weighted by the normalized answer grade $s_q$. Thus the weight is one for a
retained binary-correct answer and remains continuous for a retained MCD answer
admitted by the relative criterion. The Clinical Synthesis likelihood loss
enters the joint objective with coefficient $1.0$. Clipping and reference
regularization stabilize optimization and limit deviation from the initial
model.

\section{Experiments}
We evaluate CareHarness from four complementary perspectives: overall task performance, controlled comparisons of the reasoning harness, and robustness and medical transfer.
\label{sec:experiments}

\subsection{Evaluation Setup}
\label{sec:reference-protocol}

We evaluate six MedMemoryBench tasks~\citep{medmemorybench} on the shared
200-question clean test set. Table~\ref{tab:main-results} compares fifteen
baselines and four CareHarness variants with Qwen3-8B, gemma3-12b-it, and
Llama-3.1-8B-Instruct. Scores use a $0$--$100$ scale, and Macro equally
averages the six tasks. \ifincludeappendix\else The appendix\fi{} reports the task
definitions, data split, scoring rules, compared methods, model settings, and
run protocol.

\begin{table*}[t!]
\centering
\fontsize{5.0}{5.3}\selectfont
\renewcommand{\arraystretch}{0.88}
\setlength{\tabcolsep}{0.9pt}

\resizebox{\textwidth}{!}{%
\begin{tabular}{@{}l*{21}{l}@{}}
\toprule
& \multicolumn{7}{c}{Qwen3-8B}
& \multicolumn{7}{c}{Gemma3-12B-IT}
& \multicolumn{7}{c}{Llama-3.1-8B-Instruct} \\
\cmidrule(lr){2-8}\cmidrule(lr){9-15}\cmidrule(l){16-22}
Method & EEM & TLA & SUA & MQ & IG & MCD & Macro
& EEM & TLA & SUA & MQ & IG & MCD & Macro
& EEM & TLA & SUA & MQ & IG & MCD & Macro \\
\midrule
\multicolumn{22}{@{}l}{\textit{Unstructured retrieval}} \\
Long-Context
& 40.0 & 27.5 & 65.0\textsuperscript{$\ddagger$} & 47.5 & \textbf{27.5} & 7.9\textsuperscript{$\dagger$} & 35.9
& 37.5 & 17.5 & 45.0 & \textbf{55.0} & 12.5 & 1.7 & 28.2
& 40.0 & 12.5 & 45.0 & 55.0 & 2.5 & 2.9\textsuperscript{$\ddagger$} & 26.3 \\
BM25
& 5.0 & 7.5 & 5.0 & 42.5 & 7.5 & 4.4 & 12.0
& 5.0 & 10.0 & 20.0 & 47.5 & 15.0\textsuperscript{$\ddagger$} & 5.4\textsuperscript{$\dagger$} & 17.2
& 5.0 & 10.0 & 5.0 & 55.0 & 0.0 & 1.2 & 12.7 \\
Embedding
& 60.0 & 50.0 & 55.0 & 47.5 & \textbf{27.5} & 6.3\textsuperscript{$\ddagger$} & 41.1
& 60.0\textsuperscript{$\ddagger$} & 60.0\textsuperscript{$\dagger$} & 50.0\textsuperscript{$\ddagger$} & 45.0 & 22.5\textsuperscript{$\dagger$} & 5.3\textsuperscript{$\ddagger$} & 40.5
& 52.5 & 55.0\textsuperscript{$\dagger$} & 50.0\textsuperscript{$\ddagger$} & \textbf{65.0} & 5.0\textsuperscript{$\ddagger$} & 3.0\textsuperscript{$\dagger$} & 38.4 \\
\midrule
\multicolumn{22}{@{}l}{\textit{Graph-based memory}} \\
GraphRAG
& 12.5 & 22.5 & 30.0 & 30.0 & 12.5\textsuperscript{$\dagger$} & 3.3 & 18.5
& 20.0 & 15.0 & 10.0 & 30.0 & 2.5 & 0.9 & 13.1
& 10.0 & 2.5 & 20.0 & 25.0 & 0.0 & 1.3 & 9.8 \\
HippoRAG-v2
& 32.5 & 2.5 & 55.0 & 57.5\textsuperscript{$\ddagger$} & 2.5 & 0.9 & 25.1
& 50.0 & 7.5 & 35.0 & 40.0 & 5.0 & 0.1 & 22.9
& 15.0 & 7.5 & 10.0 & 27.5 & 0.0 & 0.0 & 10.0 \\
ReMem
& 17.5 & 15.0 & 15.0 & 40.0 & 0.0 & 0.0 & 14.6
& 5.0 & 5.0 & 0.0 & 30.0 & 2.5 & 0.1 & 7.1
& 7.5 & 5.0 & 5.0 & 40.0 & 0.0 & 0.4 & 9.6 \\
\midrule
\multicolumn{22}{@{}l}{\textit{Extracted-memory systems}} \\
Mem0
& 17.5 & 0.0 & 20.0 & 40.0 & 5.0 & 0.8 & 13.9
& 7.5 & 7.5 & 10.0 & 52.5\textsuperscript{$\dagger$} & 0.0 & 0.3 & 13.0
& 0.0 & 0.0 & 5.0 & 27.5 & 2.5 & 0.5 & 5.9 \\
A-Mem
& 65.0 & 62.5 & 70.0\textsuperscript{$\dagger$} & 45.0 & 10.0\textsuperscript{$\ddagger$} & \textbf{12.5} & 44.2
& 57.5 & 50.0 & 35.0 & 45.0 & \textbf{27.5} & \textbf{5.4} & 36.7
& 62.5 & 52.5\textsuperscript{$\ddagger$} & 35.0 & 60.0\textsuperscript{$\ddagger$} & 0.0 & 1.3 & 35.2 \\
MemOS
& 42.5 & 27.5 & 55.0 & 52.5 & 10.0\textsuperscript{$\ddagger$} & 1.1 & 31.4
& 47.5 & 30.0 & 50.0\textsuperscript{$\ddagger$} & \textbf{55.0} & 5.0 & 1.9 & 31.6
& 32.5 & 15.0 & 10.0 & 42.5 & 2.5 & 0.6 & 17.2 \\
MemRL
& 37.5 & 32.5 & 50.0 & 47.5 & 10.0\textsuperscript{$\ddagger$} & 5.6 & 30.5
& 45.0 & 35.0 & 45.0 & 50.0\textsuperscript{$\ddagger$} & 22.5\textsuperscript{$\dagger$} & 3.3 & 33.5
& 45.0 & 40.0 & 25.0 & 37.5 & 0.0 & \textbf{5.3} & 25.5 \\
LightMem
& 47.5 & 35.0 & 45.0 & 37.5 & 7.5 & 2.8 & 29.2
& 42.5 & 37.5 & 45.0 & 50.0\textsuperscript{$\ddagger$} & 12.5 & 1.4 & 31.5
& 35.0 & 20.0 & 25.0 & 42.5 & 0.0 & 1.4 & 20.6 \\
\midrule
\multicolumn{22}{@{}l}{\textit{Multi-store systems}} \\
MIRIX
& 15.0 & 5.0 & 15.0 & 42.5 & 2.5 & 1.6 & 13.6
& 10.0 & 5.0 & 15.0 & 52.5\textsuperscript{$\dagger$} & 5.0 & 0.8 & 14.7
& 0.0 & 0.0 & 5.0 & 22.5 & 0.0 & 1.6 & 4.8 \\
\midrule
\multicolumn{22}{@{}l}{\textit{General-purpose harnesses}} \\
OpenClaw
& 30.0 & 10.0 & 10.0 & 42.5 & 0.0 & 1.5 & 15.7
& 2.5 & 2.5 & 5.0 & 35.0 & 0.0 & 0.0 & 7.5
& 0.0 & 2.5 & 5.0 & 17.5 & 0.0 & 0.0 & 4.2 \\
Hermes
& 7.5 & 5.0 & 5.0 & 35.0 & 0.0 & 0.2 & 8.8
& 7.5 & 0.0 & 5.0 & 35.0 & 0.0 & 0.7 & 8.0
& 0.0 & 2.5 & 10.0 & 22.5 & 0.0 & 0.9 & 6.0 \\
Codex CLI
& 10.0 & 0.0 & 5.0 & 35.0 & 0.0 & 0.4 & 8.4
& 7.5 & 0.0 & 5.0 & 35.0 & 0.0 & 1.1 & 8.1
& 0.0 & 0.0 & 10.0 & 17.5 & 0.0 & 0.7 & 4.7 \\
\midrule
\multicolumn{22}{@{}l}{\textit{CareHarness}} \\
CareHarness Native
& 80.0\textsuperscript{$\ddagger$} & 65.0 & 45.0 & \textbf{62.5} & 2.5 & 2.0 & 42.8
& 67.5\textsuperscript{$\dagger$} & 55.0 & 65.0\textsuperscript{$\dagger$} & 50.0\textsuperscript{$\ddagger$} & 7.5 & 2.9 & 41.3
& 67.5\textsuperscript{$\ddagger$} & 55.0\textsuperscript{$\dagger$} & 45.0 & 30.0 & 2.5 & 0.1 & 33.4 \\
CareHarness SFT
& \textbf{87.5} & 67.5\textsuperscript{$\ddagger$} & 60.0 & 55.0 & 7.5 & 1.3 & 46.5\textsuperscript{$\dagger$}
& 67.5\textsuperscript{$\dagger$} & 57.5\textsuperscript{$\ddagger$} & 65.0\textsuperscript{$\dagger$} & 47.5 & 12.5 & 2.9 & 42.2\textsuperscript{$\ddagger$}
& \textbf{77.5} & \textbf{57.5} & 50.0\textsuperscript{$\ddagger$} & 62.5\textsuperscript{$\dagger$} & 10.0\textsuperscript{$\dagger$} & 0.0 & 42.9\textsuperscript{$\ddagger$} \\
CareHarness EAR-RL
& \textbf{87.5} & \textbf{75.0} & 50.0 & 60.0\textsuperscript{$\dagger$} & 0.0 & 3.6 & 46.0\textsuperscript{$\ddagger$}
& \textbf{72.5} & \textbf{62.5} & \textbf{70.0} & 50.0\textsuperscript{$\ddagger$} & 12.5 & 2.8 & \textbf{45.1}
& 75.0\textsuperscript{$\dagger$} & 50.0 & \textbf{65.0} & 60.0\textsuperscript{$\ddagger$} & 10.0\textsuperscript{$\dagger$} & 0.0 & 43.3\textsuperscript{$\dagger$} \\
CareHarness SFT+EAR-RL
& 85.0\textsuperscript{$\dagger$} & 72.5\textsuperscript{$\dagger$} & \textbf{75.0} & \textbf{62.5} & 7.5 & 2.2 & \textbf{50.8}
& 67.5\textsuperscript{$\dagger$} & 60.0\textsuperscript{$\dagger$} & \textbf{70.0} & 47.5 & 15.0\textsuperscript{$\ddagger$} & 5.2 & 44.2\textsuperscript{$\dagger$}
& \textbf{77.5} & \textbf{57.5} & 55.0\textsuperscript{$\dagger$} & 57.5 & \textbf{17.5} & 1.4 & \textbf{44.4} \\
\bottomrule
\end{tabular}%
}

\caption{MedMemoryBench clean results for the two held-out test personas ($0$--$100$; higher is better). The three backbones are horizontal column groups, each containing all seven metrics. Values are displayed to one decimal place; rank marks are computed from the full-precision scores. Within each backbone and metric, \textbf{bold} marks the highest value; \textsuperscript{$\dagger$} and \textsuperscript{$\ddagger$} mark the second- and third-highest distinct values, with ties sharing a mark. Evaluation details and resource measurements are reported in \ifincludeappendix\else the appendix\fi.}
\label{tab:main-results}
\end{table*}

\subsection{Main Task Performance}
\label{sec:task-performance}

Table~\ref{tab:main-results} gives the complete task-level comparison across
all 19 methods and three backbones. 

\paragraph{Overall ranking.}
On Qwen3-8B, CareHarness SFT+EAR-RL obtains the highest Macro score ($50.8$).
It exceeds A-Mem, the strongest external baseline ($44.2$),
by $6.6$ points and Native CareHarness ($42.8$) by $8.0$ points.
CareHarness variants also occupy the top Macro positions for the other
backbones. Standalone EAR-RL is best on
gemma3-12b-it ($45.1$), and sequential SFT+EAR-RL is best on
Llama-3.1-8B-Instruct ($44.4$). The identity of the best training strategy is
therefore backbone-dependent, but the strongest CareHarness variant achieves the highest Macro score across all three backbones in these runs.

\paragraph{Cross-backbone margin.}
The leading external baseline also changes with the backbone: A-Mem reaches
$44.2$ Macro with Qwen3-8B, whereas Embedding is strongest with gemma3-12b-it
($40.5$) and Llama-3.1-8B-Instruct ($38.4$). The best CareHarness condition
exceeds these backbone-matched baselines by $6.6$, $4.6$, and $6.0$ points,
respectively. Thus the result is not driven solely by one weak comparison set
or by one training schedule. At the same time, the variation in both the
winning CareHarness variant and the size of its margin cautions against
treating the learned policy as backbone-invariant.

\paragraph{Remaining weakness.}
Multi-hop clinical deduction remains difficult for the entire comparison:
all evaluated systems score below $13$ on the $0$--$100$ MCD scale, including
retrieval, memory, and harness-based methods. These uniformly low absolute
scores indicate that the benchmark's compositional reasoning task remains
largely unsolved rather than exposing a limitation unique to CareHarness.
At the same time, CareHarness consistently improves EEM, TLA, and SUA and
achieves the highest Macro score across all three backbones. Its primary
contribution is therefore stronger source-grounded longitudinal evidence
access and reasoning control: it helps the model locate, preserve, organize,
and assign credit to relevant patient-history evidence. MCD additionally
requires multiple temporally separated facts to be composed into a valid
reasoning chain and a new clinical conclusion. Further progress on this task
will likely require explicit supervision or credit assignment over multi-step
reasoning chains, complementing the evidence-level control developed here.

\paragraph{Training strategy.}
Table~\ref{tab:main-results} shows that the two EAR-RL-based variants are
consistently among the strongest CareHarness configurations. Sequential
SFT+EAR-RL ranks first with Qwen3-8B and Llama-3.1-8B-Instruct, while
standalone EAR-RL ranks first with gemma3-12b-it. This supports the effectiveness of the
proposed reward-based optimization. 
Considering the individual task metrics rather than Macro alone,
standalone EAR-RL and SFT+EAR-RL exhibit broadly comparable performance
profiles. Adding SFT does not produce a consistent improvement across EEM,
TLA, SUA, MQ, IG, and MCD; gains on some dimensions are often accompanied by
declines on others. This suggests that EAR-RL alone can convert the
evidence-attributed reward into effective evidence-seeking and task-solving
behavior without requiring supervised initialization.
Additionally, \ifincludeappendix\else the appendix\fi{} reports token usage.

\subsection{Controlled Reasoning-Harness Comparisons}
\label{sec:harness-comparisons}

Table~\ref{tab:harness-comparison} compares Native CareHarness with three
reduced configurations on the same 200 clean questions. The complete harness
achieves the highest Macro score of $42.83$, exceeding the handbook-free
variant by $6.72$ points, the generic tool controller by $11.88$ points, and
the raw dialogue window by $12.26$ points. These comparisons indicate that the
performance gain does not arise from access to the patient history alone, but
from how CareHarness structures the state and controls evidence acquisition
and synthesis.

\begin{table}[H]
\centering
\footnotesize
\renewcommand{\arraystretch}{1.02}
\setlength{\tabcolsep}{1.2pt}
\begin{tabular*}{\columnwidth}{@{\extracolsep{\fill}}lrrrrrrr@{}}
\toprule
Setting & EEM & TLA & SUA & MQ & IG & MCD & Macro \\
\midrule
$\mathcal{S}$+$\mathcal{A}$+$\mathcal{K}$ & 80.00 & 65.0 & 45.0 & 62.5 & 2.5 & 1.98 & 42.8 \\
$\mathcal{S}$+$\mathcal{A}$ & 70.00 & 55.00 & 45.00 & 30.00 & 15.00 & 1.69 & 36.11 \\
only $\mathcal{S}$ & 57.50 & 62.50 & 30.00 & 22.50 & 12.50 & 0.71 & 30.95 \\
Raw & 32.50 & 20.00 & 60.00 & 40.00 & 27.50 & 3.44 & 30.57 \\
\bottomrule
\end{tabular*}
\caption{Controlled reasoning-harness comparison with native Qwen3-8B on 200
clean MedMemoryBench questions. Specifically, $\mathcal{S}$ denotes the structured CareHarness patient
state, $\mathcal{A}$ denotes the clinician-inspired action set, and $\mathcal{K}$ denotes the clinical handbook.
$\mathcal{S}$+$\mathcal{A}$+$\mathcal{K}$ is the complete native harness; $\mathcal{S}$+$\mathcal{A}$ removes the handbook;
\emph{only $\mathcal{S}$} retains the patient state with a generic tool controller; and
\emph{Raw} answers directly from the dialogue window.}
\label{tab:harness-comparison}
\end{table}

Table~\ref{tab:harness-comparison} shows that the complete
$\mathcal{S}$+$\mathcal{A}$+$\mathcal{K}$ configuration achieves the highest Macro score and the strongest
overall balance across tasks. Among the structured variants, performance
increases consistently from \emph{only $\mathcal{S}$} to
$\mathcal{S}{+}\mathcal{A}$ and then to
$\mathcal{S}{+}\mathcal{A}{+}\mathcal{K}$, demonstrating the complementary contributions of the patient
state, clinician-inspired actions, and clinical handbook. The patient state
provides a structured representation of the longitudinal record, the action
set supports targeted evidence acquisition, and the handbook regulates
evidence assessment and the handoff to clinical synthesis. 
Our experiment demonstrates that their combination
is effective for exact recall, temporal localization, and
multiple-choice selection, where reliable access to specific evidence is
essential.
However, the complete harness is weaker on some inference-oriented tasks,
particularly IG. Its evidence-sufficiency rules may be overly conservative,
restricting open-ended synthesis. Future work can introduce task-adaptive
handoff rules and reasoning supervision while preserving evidence grounding.

\subsection{Robustness and Medical Transfer}
\label{sec:robustness-transfer}

Table~\ref{tab:planned-datasets} summarizes the robustness and transfer results.
EAR-RL scores $5.58$ points above
Native on noisy histories, compared with a $3.19$-point gap on clean histories.
On MedLoCoMo~\citep{medlocomo}, EAR-RL also improves
the overall score from $45.04$ to $50.89$, indicating transfer beyond the
training benchmark.

\begin{table}[H]
\centering
\small
\begin{tabular*}{\columnwidth}{@{\extracolsep{\fill}}lrrr@{}}
\toprule
Evaluation & Native & EAR-RL & $\Delta$ \\
\midrule
MedMemoryBench clean & 42.83 & 46.02 & +3.19 \\
MedMemoryBench noisy & 39.99 & 45.57 & +5.58 \\
MedLoCoMo & 45.04 & 50.89 & +5.85 \\
\bottomrule
\end{tabular*}
\caption{Qwen3-8B robustness and transfer results on a $0$--$100$ scale. MedMemoryBench reports Macro. The clean row repeats the main comparison. MedLoCoMo reports its overall score over 282 questions from two patients, using the same English \emph{Answer} format for both conditions. $\Delta$ is EAR-RL minus Native.}
\label{tab:planned-datasets}
\end{table}

\section{Conclusion}

We present \method as a complete clinical reasoning harness: a BPS-grounded,
source-preserving patient state; a clinician-inspired action set for focused
chart review, encounter reconstruction, course tracing, evidence triage, and
synthesis; and a handbook governing action use, evidence sufficiency, and
handoff. \earrl constructs action rewards from evidence-piece
annotations, dependency-preserving marginal credit, terminal outcomes, and
step costs, then jointly adapts Policy and Clinical Synthesis. Across all three
backbones, the strongest EAR-RL-based CareHarness variant ranks first and
exceeds the strongest backbone-matched external baseline by
$4.58$--$6.62$ Macro points, supporting the effectiveness of source-grounded
longitudinal evidence access and reasoning control. Additional evaluations on
harness components, noisy patient histories, and MedLoCoMo provide initial
evidence of robustness and cross-benchmark transfer.

\clearpage
\section*{Limitations}

Although CareHarness improves overall performance across the evaluated
backbones, the gains are not uniform across all task types, and multi-hop
clinical deduction remains comparatively challenging in some settings. Future
work can strengthen this capability through more explicit supervision of
multi-step evidence composition and credit assignment over complete reasoning
chains. Our experiments cover the clean and noisy conditions of
MedMemoryBench together with transfer evaluation on MedLoCoMo. Evaluating on
additional longitudinal healthcare datasets, clinical specialties, languages,
and documentation styles would further characterize the scope of the observed
gains. Several MedMemoryBench tasks use the official model-based evaluation
protocol with a shared automatic Judge. Applying the same evaluator to every
method supports controlled comparison, but the resulting scores may still be
sensitive to the Judge model and rubric. Future evaluation can complement this
protocol with clinician review and multiple independent evaluators. Finally,
the current study considers three backbone models; extending the evaluation to
additional model families and scales is a natural direction for future work.

\section*{Ethical Considerations}

This study uses only publicly available benchmark datasets and does not involve
new patient recruitment, clinical intervention, or collection of private
patient data. All data are used solely for research evaluation in accordance
with the corresponding dataset terms.

\bibliography{references}

\end{document}